\documentclass[11pt]{article}
\usepackage[preprint]{acl}
\usepackage{times}
\usepackage{latexsym}
\usepackage[T1]{fontenc}
\usepackage[utf8]{inputenc}
\usepackage{microtype}
\usepackage{booktabs}
\usepackage{graphicx}
\usepackage{array}
\usepackage{amsmath,amssymb}
\usepackage{colortbl,float}
\newcommand{\generationgroup}[2]{%
  \rowcolor[rgb]{0.902,0.935,0.965}%
  \multicolumn{#1}{c}{\footnotesize\color[rgb]{0,0,0}\bfseries\itshape #2}\\}

\newcolumntype{L}[1]{w{l}{\dimexpr#1\linewidth-2\tabcolsep\relax}}
\newcolumntype{C}[1]{w{c}{\dimexpr#1\linewidth-2\tabcolsep\relax}}

\newcommand{\werhead}{\textbf{\footnotesize WER}}
\newcommand{\nisqahead}{\textbf{\footnotesize NISQA}}
\newcommand{\speedhead}{\textbf{Speedup}}
\newcolumntype{R}[1]{w{r}{\dimexpr#1\linewidth-2\tabcolsep\relax}}

\title{PACT-TTS: Learning to Coordinate\\Parallel Decisions for One-Pass Speech Synthesis}
\author{
\textbf{Wenxu Jia}\textsuperscript{1,2,*},\quad
\textbf{Zihan Zhang}\textsuperscript{2,*},\quad
\textbf{Dongjie Fu}\textsuperscript{2},\quad
\textbf{Xize Cheng}\textsuperscript{2},\quad
\textbf{Yongbo He}\textsuperscript{1,2},\\[2pt]
\textbf{Yaocheng Tang}\textsuperscript{2},\quad
\textbf{Linjun Li}\textsuperscript{1},\quad
\textbf{Wenshi Chen}\textsuperscript{1},\quad
\textbf{Tao Jin}\textsuperscript{2,$\dagger$}\\[4pt]
{\normalfont\textsuperscript{1}Meituan \qquad \textsuperscript{2}Zhejiang University}\\[2pt]
{\normalfont\small \textsuperscript{*}Equal contribution. \qquad \textsuperscript{$\dagger$}Corresponding author.}
}

\newcommand{\localDistillWER}{1.56}
\newcommand{\localDistillNISQA}{4.278}

\begin{document}
\maketitle
\raggedbottom

\begin{abstract}
One-pass speech synthesis requires coordinating thousands of acoustic predictions without autoregressive decoding or iterative refinement. Training such models is equally difficult because timing and pronunciation variations across valid readings obscure which codec tokens cause a misread word. We introduce \mbox{PACT-TTS}, which uses word alignment for both parallel generation and fine-grained credit assignment. Predicted word boundaries establish a shared timeline across frames and codebooks while locating misread words in the model's own speech. We compare matched local edits of equal size and learn from replacements that uniquely restore the intended word. We then distill the corrected model's iterative block predictions so the one-pass model generates each word jointly with its acoustic context. Across four English benchmarks, \mbox{PACT-TTS} achieves the lowest latency among 19 systems, synthesizing four to five minutes of speech in under a second and running up to $412\times$ faster than autoregressive baselines while maintaining competitive intelligibility and predicted naturalness.
\end{abstract}

\section{Introduction}

Text specifies word order but leaves word timing open \citep{ren2021fastspeech2}. Two speakers can take exactly one second to say \emph{green tea} yet start \emph{tea} at different times, so a frame near the boundary may carry the end of \emph{green} in one reading and the onset of \emph{tea} in another. Autoregressive models track their progress through the text using earlier speech tokens \citep{du2024cosyvoice2,hu2026qwen3tts}, while iterative models revise earlier choices as acoustic context accumulates across multiple passes \citep{mehta2024matcha,wang2025maskgct,chen2025f5tts,zhu2026omnivoice}. Both paradigms incur substantial latency as passages grow long \citep{pan2026swanbench}. A one-pass text-to-speech (TTS) synthesizer removes sequential decoding, yet it must coordinate every position around a single reading before observing any of its own predictions. At 25 frames per second with eight codebooks, even ten seconds of speech require 2,000 simultaneous token predictions \citep{boson2025higgs}.

Variation across valid readings also complicates credit assignment during training. Recent post-training methods use recognition or preference feedback to penalize misread utterances \citep{anastassiou2024seedtts,du2025cosyvoice3,gao2025diffro}, and finer-grained approaches localize rewards to specific words or segments \citep{yao2025fpo,wang2026w3ar,liu2026loca}. Yet when a recognizer transcribes \emph{blew} as \emph{flew}, identifying the affected word still leaves open which tokens to replace. Differences in timing, pitch or emphasis cause many codec tokens to differ from a reference recording even where every word is correct. A word boundary narrows the search to a short span of frames, but each frame still spans eight codebook tokens. Which changes to the model's own predictions would restore \emph{blew} while preserving the surrounding speech?

We introduce \textbf{\mbox{PACT-TTS}}, which uses word alignment in both directions to assign linguistic content to each acoustic frame during synthesis and map word errors back to candidate frames during training. Duration prediction has long guided parallel spectrogram synthesis and codec alignment \citep{ren2019fastspeech,ren2021fastspeech2,xin2024ralle}. In \mbox{PACT-TTS}, predicted word boundaries give all eight codebooks a shared timeline. Frames within a word share its embedding, while phoneme embeddings distinguish sounds within that word. Figure~\ref{fig:pact-overview} shows how a pretrained bidirectional speech language model \citep{zhu2026omnivoice} uses these aligned cues to predict all codec tokens in one forward pass.

Even with word alignment, one-pass synthesis still produces local mispronunciations. To pinpoint which tokens need correction, a frozen teacher proposes local edits in the misread word's window, and we test two equal halves of the proposal on the student's speech with surrounding tokens fixed. In Figure~\ref{fig:pact-edit}, both halves replace eight tokens, yet only one restores \emph{blew} under two recognizers without adding errors elsewhere. Comparing equal-sized edits isolates pronunciation-critical changes from prosodic variation, so when only one half passes, it supplies sparse training targets. Since one-pass inference predicts words and context jointly, a frozen copy of the corrected student then refines entire speech blocks iteratively for one-pass distillation. Our main contributions are summarized below.
\par\allowbreak
\begin{samepage}
\begin{itemize}
    \item \textbf{Word-aligned parallel generation.} Predicted word boundaries establish a shared linguistic timeline, enabling a pretrained bidirectional speech language model to coordinate token predictions across all frames and codebooks in one pass.
    \item \textbf{Intervention-based credit assignment.} Matched local edits translate word-level feedback into sparse, jointly verified codec supervision, while block self-distillation teaches the one-pass model to generate words and context together.
    \item \textbf{Synthesis efficiency.} Across four English benchmarks, \mbox{PACT-TTS} achieves the lowest latency among 19 systems, running up to $412\times$ faster than autoregressive baselines while maintaining competitive quality and consistent long-form intelligibility.
\end{itemize}
\end{samepage}

\section{Related Work}

\subsection{Generation Paradigms for Speech Synthesis}

Speech synthesizers differ in how they coordinate predictions across time.
FastSpeech 2 uses predicted phoneme durations to generate spectrogram frames in parallel \citep{ren2021fastspeech2}.
Autoregressive models such as CosyVoice~2 and Qwen3-TTS condition each prediction on earlier speech tokens \citep{du2024cosyvoice2,hu2026qwen3tts}.
RALL-E additionally uses predicted durations to guide attention during autoregressive decoding \citep{xin2024ralle}.
Matcha-TTS updates continuous acoustic features through flow matching \citep{mehta2024matcha}, while MaskGCT and OmniVoice progressively fill masked token sequences \citep{wang2025maskgct,zhu2026omnivoice}.

In image synthesis, Jeveration \citep{liu2026jeveration} coordinates parallel predictions through a shared random state. In speech, \mbox{PACT-TTS} uses predicted word boundaries to coordinate all eight codebooks in a single pass through OmniVoice's bidirectional Transformer.

\subsection{Training Paradigms for Speech Synthesis}

A reference recording provides one valid reading of a sentence, but many deviations from its codec tokens preserve every word.
Seed-TTS and CosyVoice~3 use feedback on synthesized speech to improve robustness and intelligibility \citep{anastassiou2024seedtts,du2025cosyvoice3}.
W3AR derives word-level rewards from a speech recognizer's cross-attention \citep{wang2026w3ar}, and LoCA uses recognition errors to redistribute sentence-level advantages across acoustic frames \citep{liu2026loca}.
These signals help locate errors but leave open which token replacements would correct them in the student's own speech.

Speech editing models such as VoiceCraft can infill a span of codec tokens given the surrounding speech \citep{peng2024voicecraft}.
We use infilling to test competing corrections for a single word. By comparing equal-sized subsets of the same teacher proposal, we can hold the acoustic context and the number of changes fixed while varying which codes we replace.

\section{Method}
\label{sec:pact-method}

We use word boundaries to assign a linguistic context to each acoustic frame and to locate candidate corrections during training.

\begin{figure*}[!t]
  \centering
  \includegraphics[width=.94\textwidth]{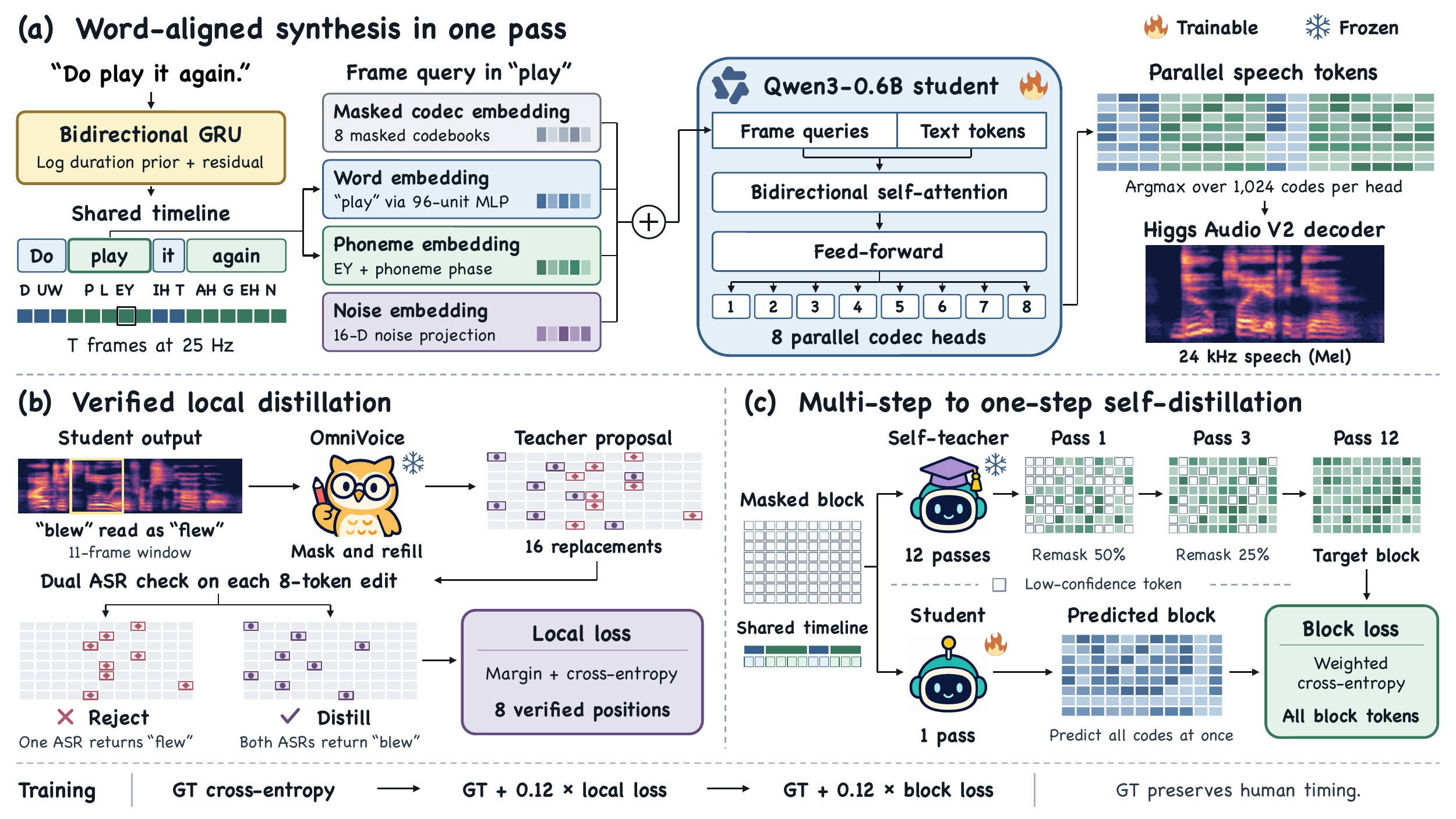}
  \caption{\textbf{PACT-TTS.} Panel~a shows how word alignment guides one-pass prediction across eight codebooks. Panel~b tests two complementary edits with one replacement per codebook in each. Panel~c distills the 12-pass predictions of a frozen copy of the student.}
  \label{fig:pact-overview}
\end{figure*}

\subsection{Word-Aligned Parallel Generation}
\label{sec:pact-alignment}

We initialize the student with OmniVoice's bidirectional Qwen3 backbone and codec prediction heads \citep{zhu2026omnivoice,yang2025qwen3}.

\paragraph{A shared timeline.}
OmniVoice's duration estimator predicts the total frame count $T$ from text. With $T$ fixed, we learn how to distribute these frames across words and the leading and trailing pauses. We obtain each word's duration prior $d_i^0$ by summing its phoneme priors and adjusting for lexical context and punctuation. A bidirectional GRU uses lexical, phonetic and positional features to predict a log-duration residual $\delta_i$ for each word and pause. The duration fractions and boundaries are
\begin{equation}
 \mathbf p=\operatorname{softmax}(\log\mathbf d^0+\boldsymbol\delta),
 \quad b_i=T\sum_{j\le i}p_j.
 \label{eq:pact-time}
\end{equation}
We divide each predicted word span in proportion to its phoneme duration priors. Each frame inherits the word and phoneme whose intervals contain its center. All eight codebooks share these assignments.

\paragraph{Parallel codec prediction.}
All frames assigned to the same word share a projected word embedding. For each masked frame query, we combine this representation with a noise embedding and a phoneme embedding that encodes the phoneme and the frame's position within it.

Given the aligned frame representations, Qwen3 predicts all codec tokens in a single forward pass. At each frame, we select the most probable token from each of the eight codebooks. Higgs Audio V2 \citep{boson2025higgs} decodes the resulting sequence into a 24\,kHz waveform.

\subsection{Verified Local Distillation}
\label{sec:pact-distillation}

Differences between teacher and student tokens can reflect pronunciation errors or valid variations in timing and prosody. Even when we know which word was misread, we still need to identify which tokens to change. We test local edits directly on the student's speech to determine which replacements restore the word in context.

\paragraph{Error localization on student rollouts.}
Given text $X$ and alignment $A$, the student predicts $\mathbf Z\in\mathcal V^{T\times K}$ in one pass, where $T$ is the frame count, $K=8$ the number of codebooks and $\mathcal V$ the codec vocabulary. We decode $\mathbf Z$ and align the transcripts of two independent recognizers, a CTC-based recognizer and QwenASR, to $X$. We select words for which both report a substitution or deletion. We reserve Whisper-large-v3 for evaluation.

We center an editing window $\mathcal W_i$ on the predicted span of each selected word $i$. Its length is the span length plus four frames, clipped to 8--26 frames.

\begin{figure*}[!t]
  \centering
  \includegraphics[width=.92\textwidth]{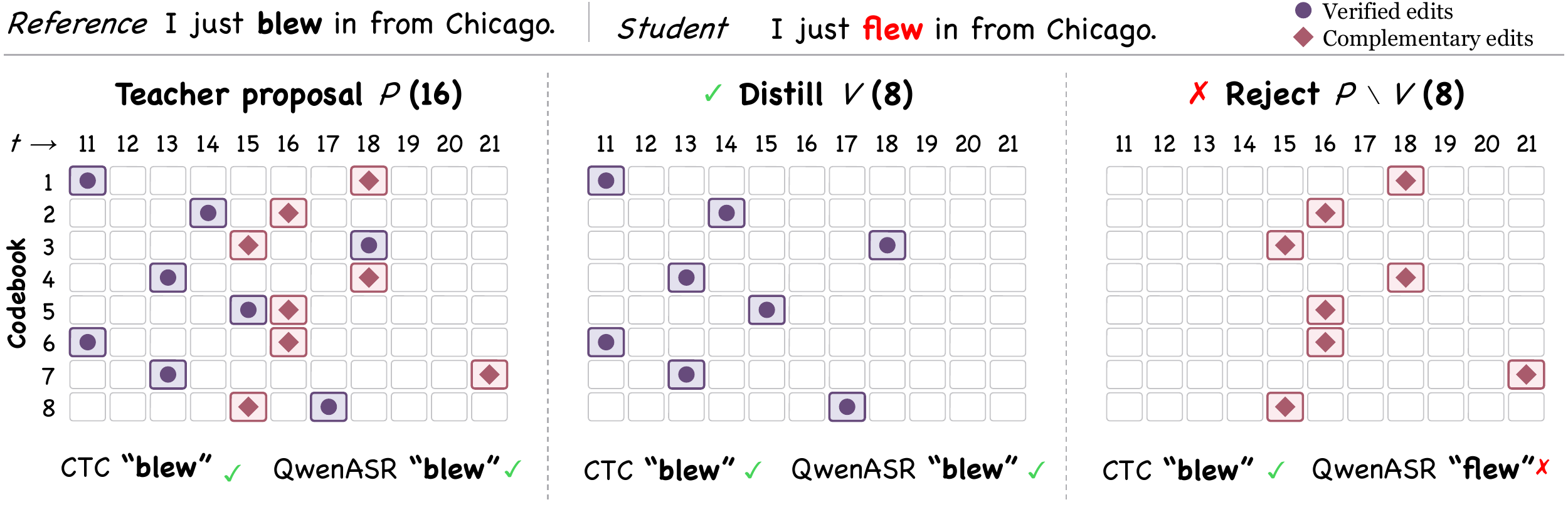}
  \caption{\textbf{Matched codec interventions.} Each half of the teacher proposal $P$ replaces one token per codebook in the original student output. Only $V$ restores \emph{blew} under both recognizers, so its eight replacements supply the training targets.}
  \label{fig:pact-edit}
\end{figure*}

\paragraph{Local teacher proposals.}
For each target word, we independently sample four masks. To form each mask $P$, we uniformly sample two distinct frames per codebook within $\mathcal W_i$, yielding $2K=16$ positions. A frozen OmniVoice teacher fills each mask in one pass given the text and unmasked student tokens. At each position $j$, we exclude the original token $z_j$ and renormalize the probabilities. We select the most probable alternative $u_j$ and use its probability as the confidence score.

For each of the first two proposals, we remask the eight least confident replacements. The teacher predicts them again in a single pass, now conditioned on the other eight replacements. This gives us four initial proposals and two refinements. All six preserve the student's timing and all tokens outside their respective masks.

\paragraph{Matched intervention verification.}
For $S\subseteq P$, we apply only the replacements in $S$ to the original student output and decode the full sequence. We set $a_i(S)=1$ if both recognizers recover word $i$ and neither reports more errors on either neighbor or the utterance as a whole. Otherwise, $a_i(S)=0$.

We select the passing proposal with the fewest total errors across both transcripts. To test whether eight replacements suffice, we apply each half, $V$ and $P\setminus V$, separately to the original student output.

We randomly assign one replacement per codebook to each half, matching both edit count and codebook coverage. The credit of $V$ is
\begin{equation}
  C_i(V)=a_i(V)-a_i(P\setminus V).
  \label{eq:pact-edit}
\end{equation}
When exactly one half passes, we retain it as $V^\star$. Credit applies to the group because the effect of one replacement may depend on the others.

Figure~\ref{fig:pact-edit} illustrates this comparison for \emph{I just blew in from Chicago}. The student's \emph{blew} is transcribed as \emph{flew}. Its predicted span covers seven frames from 0.52 to 0.80\,s. Extending the span by two frames on either side gives an 11-frame window. Both interventions replace one token per codebook, yet only one restores \emph{blew} under both recognizers. Its eight replacements supply the local targets.

\paragraph{Learning from verified corrections.}
For each retained position $j\in V^\star$, let $\Delta_j=\ell_j(u_j)-\ell_j(z_j)$ be the logit gap between the teacher's replacement and the student's original token. We combine a preference margin $m$ with the replacement's cross-entropy $h_j=\operatorname{CE}(\ell_j,u_j)$,
\begin{equation}
  \mathcal L_{\mathrm{loc}}=
  \underset{j\in V^\star}{\mathbb E}
  \frac{\operatorname{softplus}(m-\Delta_j)+\alpha h_j}{1+\alpha},
  \label{eq:pact-local}
\end{equation}
with $m=1$ and $\alpha=0.15$. The margin term encourages the verified replacement to outrank the original prediction, while cross-entropy supervises its selection over the full codebook. We apply this loss only at verified positions, with all acoustic tokens masked as at inference.

\subsection{Multi-Step to One-Step Self-Distillation}
\label{sec:pact-self-distillation}

Local verification establishes that a set of replacements jointly restores the target word in a fixed acoustic context. The local loss treats each replacement as a separate target. Some replacements may be redundant, while others may work only in combination with specific neighboring tokens. With all acoustic positions masked, the student must also predict these neighboring tokens. If they change, the verified edits may no longer restore the word.

We therefore extend supervision to the entire speech block. A frozen copy of the locally corrected student serves as the self-teacher and iteratively refines the block on the student's linguistic timeline. The student learns to predict the target word and its acoustic context together in one pass.

\paragraph{Iterative token refinement.}
Given text $X$ and alignment $A$, the frozen teacher starts with all $M=TK$ positions masked. Let $H_s=(\mathbf Z^{(s)},\mathbf q^{(s)})$ denote the tokens and their confidence scores after step $s$. At step $s$, we update $H_s$ and select the next mask by
\begin{equation}
\begin{aligned}
 H_s &= \mathcal R_{\bar\theta}(X,A,H_{s-1},\mathcal M_s),\\
 \mathcal M_{s+1} &=\operatorname{BottomK}(\mathbf q^{(s)},m_s).
\end{aligned}
\label{eq:pact-refinement}
\end{equation}
At positions in $\mathcal M_s$, the update $\mathcal R_{\bar\theta}$ masks the current tokens, predicts the most probable replacements and records their probabilities. Other positions retain their tokens and scores. For $s<S$, we remask the $m_s=\max(1,\lfloor M/(s+1)\rfloor)$ least confident positions, giving the teacher more acoustic context at each step.

\paragraph{Sequence-level self-distillation.}
We use the two recognizers from Section~\ref{sec:pact-distillation} to locate residual word errors in the corrected student's one-pass output. We group consecutive words into blocks by phoneme count and punctuation. For each selected error, we distill the block containing the misread word. The teacher and student share the same word boundaries and frame allocation, so corresponding positions refer to the same linguistic content.

For the selected block, let $f_\theta^{(1)}(X,A)$ denote the student's logits from a single fully masked pass. The student learns the frozen teacher's $S$-step predictions by minimizing
\begin{equation}
 \mathcal L_{\mathrm{SD}}=\operatorname{CE}_{w}
 \bigl(f_\theta^{(1)}(X,A),\mathbf Z_{\bar\theta}^{(S)}\bigr).
 \label{eq:pact-block}
\end{equation}
Here $\operatorname{CE}_{w}$ averages the token cross-entropy over all frames in the block with normalized weights $w_k$ across codebooks. Local supervision covers only verified replacements. Here the loss covers every token in the block, so the student learns to predict the word and its context jointly.

\paragraph{Training objectives.}
We retain the codebook-weighted ground-truth (GT) loss $\mathcal L_{\mathrm{GT}}$ on human recordings at their original timing throughout training. After supervised fine-tuning, we add $\lambda\mathcal L_{\mathrm{loc}}$ for local correction and then replace it with $\lambda\mathcal L_{\mathrm{SD}}$ for self-distillation. We set $S=12$ and $\lambda=0.12$. We construct all distillation targets offline. Inference requires one backbone forward pass and one codec decoding pass.

\section{Experiments}
\label{sec:experiments}

\begin{table*}[!t]
  \caption{\textbf{Speech quality and synthesis latency.} Lower WER (\%) and latency are better, while higher NISQA-TTS scores are better. We average both metrics equally across Seed English, LibriTTS short (Libri-S), LibriTTS long (Libri-L) and Gutenberg. Short (ms) and Long (s) give geometric means of median latencies on one A100. Speedup is the geometric mean of the four ratios of baseline latency to \mbox{PACT-TTS} latency. \textbf{Bold} and \underline{underlining} mark the best and second-best results. CV denotes CustomVoice.}
  \label{tab:unified-quality}
  \centering
  \footnotesize
  \renewcommand{\arraystretch}{0.98}
  \setlength{\tabcolsep}{1.2pt}
  \setlength{\aboverulesep}{1.6pt}
  \setlength{\belowrulesep}{1.6pt}
  \begin{tabular}{w{l}{\dimexpr 92pt-2\tabcolsep\relax}*{5}{w{c}{\dimexpr 23pt-2\tabcolsep\relax}w{c}{\dimexpr(\linewidth-188pt)/5-23pt-2\tabcolsep\relax}}w{r}{\dimexpr 33pt-2\tabcolsep\relax}w{r}{\dimexpr 28pt-2\tabcolsep\relax}w{r}{\dimexpr 35pt-2\tabcolsep\relax}}
    \toprule
    & \multicolumn{2}{c}{\textbf{Seed English}} & \multicolumn{2}{c}{\textbf{Libri-S}} & \multicolumn{2}{c}{\textbf{Libri-L}} & \multicolumn{2}{c}{\textbf{Gutenberg}} & \multicolumn{2}{c}{\textbf{Mean}} & \multicolumn{2}{c}{\textbf{Latency}} & \multicolumn{1}{c}{\textbf{Overall}} \\
    \cmidrule(lr){2-3}\cmidrule(lr){4-5}\cmidrule(lr){6-7}\cmidrule(lr){8-9}\cmidrule(lr){10-11}\cmidrule(lr){12-13}\cmidrule(lr){14-14}
    \textbf{Model} & WER & NISQA & WER & NISQA & WER & NISQA & WER & NISQA & WER & NISQA & \multicolumn{1}{c}{Short} & \multicolumn{1}{c}{Long} & \multicolumn{1}{c}{Speedup} \\
    \midrule
    \generationgroup{14}{Direct parallel}
    FastSpeech 2 Conformer & 2.97 & 3.83 & 3.81 & 3.77 & 3.64 & 3.71 & 3.69 & 3.49 & 3.53 & 3.70 & \underline{79.2} & \underline{0.83} & 1.5$\times$ \\
    Piper & 1.42 & 3.64 & 2.12 & 3.57 & 1.62 & 3.33 & 1.87 & 3.36 & 1.76 & 3.47 & 185.5 & 6.83 & 6.6$\times$ \\
    \addlinespace[1.5pt]
    \generationgroup{14}{Iterative parallel}
    Matcha-TTS & 1.45 & 3.62 & 2.17 & 3.48 & 1.69 & 3.32 & 1.86 & 3.37 & 1.79 & 3.45 & 167.0 & 1.15 & 2.6$\times$ \\
    Supertonic 2 & 2.02 & \textbf{4.39} & 2.82 & \textbf{4.31} & 2.76 & 4.22 & 2.87 & 4.16 & 2.62 & \underline{4.27} & 245.9 & 5.30 & 6.7$\times$ \\
    Supertonic 3 & 1.09 & 4.15 & 1.96 & 4.18 & 1.93 & \textbf{4.28} & 2.02 & \textbf{4.33} & 1.75 & 4.23 & 242.8 & 5.48 & 6.8$\times$ \\
    MaskGCT & 1.50 & 4.16 & 2.41 & 4.08 & 1.89 & 4.00 & 2.41 & 3.99 & 2.05 & 4.06 & 2,581.5 & 86.60 & 87.7$\times$ \\
    OmniVoice (32 steps) & 1.23 & 4.06 & \underline{1.55} & 4.24 & \underline{1.34} & \underline{4.24} & \underline{1.50} & \underline{4.30} & \textbf{1.41} & 4.21 & 1,046.3 & 17.85 & 25.3$\times$ \\
    \addlinespace[1.5pt]
    \generationgroup{14}{Autoregressive}
    SpeechT5 & 1.42 & 2.96 & 3.41 & 2.82 & 4.80 & 2.65 & 3.76 & 2.64 & 3.35 & 2.77 & 788.1 & 46.73 & 35.6$\times$ \\
    MagpieTTS & 3.15 & \textbf{4.39} & 3.54 & 4.21 & 5.26 & 4.20 & 4.74 & 4.20 & 4.17 & 4.25 & 152.0 & 8.96 & 6.8$\times$ \\
    MOSS-TTS-Nano & 8.35 & 2.86 & 11.14 & 2.98 & 10.45 & 2.70 & 11.13 & 2.78 & 10.27 & 2.83 & 2,243.0 & 104.67 & 89.8$\times$ \\
    IndexTTS 2.5 & 1.39 & 4.28 & 1.91 & 4.11 & 2.29 & 4.13 & 1.95 & 4.08 & 1.89 & 4.15 & 2,346.1 & 102.32 & 90.8$\times$ \\
    VoxCPM2 & 1.04 & 4.16 & 1.86 & 4.03 & 1.51 & 4.12 & 3.40 & 4.14 & 1.95 & 4.11 & 3,996.8 & 234.87 & 179.6$\times$ \\
    CosyVoice 2 & 1.56 & 4.20 & 2.87 & 4.09 & 2.84 & 4.12 & 4.33 & 4.07 & 2.90 & 4.12 & 3,701.3 & 171.42 & 147.7$\times$ \\
    CosyVoice 3 & 1.19 & 4.06 & 2.80 & 4.00 & 2.48 & 4.03 & 4.30 & 4.10 & 2.69 & 4.04 & 3,561.8 & 183.68 & 150.0$\times$ \\
    CosyVoice 3 RL & \underline{0.97} & 4.12 & 2.79 & 4.12 & 2.40 & 4.01 & 3.99 & 3.97 & 2.54 & 4.06 & 3,440.6 & 179.63 & 145.8$\times$ \\
    Qwen3-TTS 0.6B Base & 1.02 & 4.21 & 1.61 & 4.18 & 6.23 & \textbf{4.28} & 1.62 & 4.28 & 2.62 & 4.24 & 7,295.6 & 370.63 & 304.9$\times$ \\
    Qwen3-TTS 1.7B Base & \textbf{0.86} & 4.13 & \textbf{1.34} & 4.07 & 1.47 & 4.23 & 4.28 & 4.06 & 1.99 & 4.12 & 7,917.2 & 403.97 & 331.6$\times$ \\
    Qwen3-TTS 1.7B CV & 2.65 & 4.21 & 2.26 & 4.06 & 2.41 & 3.92 & 4.33 & 3.88 & 2.91 & 4.02 & 8,653.9 & 569.81 & 411.7$\times$ \\
    \midrule
    \rowcolor[gray]{0.95}\textbf{PACT-TTS (ours)} & 1.16 & \underline{4.31} & 1.93 & \underline{4.30} & \textbf{1.32} & \underline{4.24} & \textbf{1.45} & 4.27 & \underline{1.47} & \textbf{4.28} & \textbf{46.2} & \textbf{0.63} & \textbf{\boldmath 1.0$\times$} \\
    \bottomrule
  \end{tabular}
\end{table*}

\subsection{Experimental Setup}

\paragraph{Datasets and Baselines.}
For short-form synthesis, we use 1,088 Seed-TTS-Eval English prompts \citep{anastassiou2024seedtts} and 4,837 LibriTTS test-clean utterances \citep{zen2019libritts}. For long-form synthesis, we construct 66 passages from consecutive LibriTTS utterances and sample 18 non-overlapping passages from three Project Gutenberg books \citep{projectgutenberg}. The Gutenberg passages average 824 words. Our 18 baselines span direct parallel, iterative parallel and autoregressive generation.

\paragraph{Implementation Details.}
We initialize \mbox{PACT-TTS} with OmniVoice's Qwen3-0.6B backbone and codec heads. Our pool contains 22,014 LJSpeech and LibriTTS recordings. After aligned fine-tuning, we perform 450 updates of verified local distillation and 150 of 12-step self-distillation. We report one-pass synthesis with Higgs Audio V2 at 24\,kHz. Appendix~\ref{sec:protocol} gives details.

\paragraph{Evaluation Metrics.}
We measure intelligibility using word error rate (WER) from Whisper-large-v3 \citep{radford2023whisper} and estimate naturalness with NISQA-TTS \citep{mittag2020naturalness}. For both metrics, overall scores give equal weight to each of the four test sets. We report median latency from text input to a complete WAV in memory on one NVIDIA A100.

\subsection{Main Results}
\label{sec:main-results}

\paragraph{Intelligibility and Naturalness.}
Of the 19 systems in Table~\ref{tab:unified-quality}, \mbox{PACT-TTS} achieves 1.47\% mean WER while retaining strong naturalness at 4.28 NISQA-TTS. Only 32-step OmniVoice has lower mean WER at 1.41\%. Its lead is largest on LibriTTS short, where WER is 1.55\% versus 1.93\%. On long passages, \mbox{PACT-TTS} leads both sets with 1.32\% on LibriTTS and 1.45\% on Gutenberg.

\mbox{PACT-TTS} retains the ability to refine its predictions. As Appendix~\ref{sec:depth} shows, a second pass lowers WER to 1.24\% and raises NISQA-TTS to 4.308, surpassing 32-step OmniVoice on both metrics.

\paragraph{Synthesis Efficiency.}
\label{sec:runtime}
One-pass \mbox{PACT-TTS} achieves the lowest latency for both input lengths in Table~\ref{tab:unified-quality} and on each benchmark in Table~\ref{tab:speed-full}. Relative to FastSpeech 2 Conformer, the fastest baseline, \mbox{PACT-TTS} achieves a $1.50\times$ geometric mean speedup, reduces overall WER by 58.4\% and raises NISQA-TTS from 3.70 to 4.28. Speedups reach $25.34\times$ over OmniVoice, $87.66\times$ over MaskGCT, $149.97\times$ over CosyVoice~3, $331.58\times$ over Qwen3-TTS 1.7B Base and $411.71\times$ over Qwen3-TTS 1.7B CustomVoice.

Median latency is 44.9\,ms on Seed English and 47.5\,ms on LibriTTS short. The speedup over 32-step OmniVoice rises from $23.22\times$ and $22.11\times$ on these sets to $27.94\times$ on LibriTTS long and $28.73\times$ on Gutenberg. Median latency is 0.647\,s on LibriTTS long and 0.613\,s on Gutenberg.

\subsection{Ablation Studies}
\label{sec:components}

\paragraph{Word-Aligned Parallel Generation.}
With all speech tokens masked, the student must infer which sound belongs at each frame. Table~\ref{tab:frame-cues} shows that mean WER reaches 79.27\% without frame-level cues.

\begin{table}[!ht]
\centering\small
\caption{\textbf{Frame-level cues.} We report mean WER (\%) for each combination of cues. Lower is better. The last row uses the full alignment configuration in Table~\ref{tab:pact-components}.}
\label{tab:frame-cues}
\setlength{\tabcolsep}{2pt}
\renewcommand{\arraystretch}{1.1}
\begin{tabular}{C{.26}C{.30}C{.44}}
\toprule
\textbf{Word} & \textbf{Phoneme} & \textbf{Mean} \werhead\\
\midrule
\textendash & \textendash & 79.27\\
$\checkmark$ & \textendash & 4.29\\
\textendash & $\checkmark$ & 2.84\\
$\checkmark$ & $\checkmark$ & \textbf{2.28}\\
\bottomrule
\end{tabular}
\end{table}

\begin{table*}[!t]
  \caption{\textbf{Ablation of training components.} All runs use human codec targets. The 2,400-step pair shares an OmniVoice initialization and 5,197 LJSpeech utterances. Frame-level alignment assigns word and phoneme embeddings to each frame. Post-training starts from aligned SFT. When checked, verified local distillation and block self-distillation apply to the first 450 and final 150 steps, respectively. Shading identifies the full \mbox{PACT-TTS} model. Bold marks the lowest WER and highest NISQA-TTS.}
  \label{tab:pact-components}
  \centering\footnotesize
  \setlength{\tabcolsep}{1.25pt}
  \renewcommand{\arraystretch}{0.98}
  \setlength{\aboverulesep}{1.5pt}
  \setlength{\belowrulesep}{1.5pt}
  \begin{tabular}{C{.099}C{.112}C{.115}C{.118}C{.076}C{.088}C{.088}C{.113}C{.084}C{.107}}
    \toprule
    & \multicolumn{3}{c}{Training components} & \multicolumn{4}{c}{WER (\%)} & \multicolumn{2}{c}{Mean}\\
    \cmidrule(lr){2-4}\cmidrule(lr){5-8}\cmidrule(lr){9-10}
    \shortstack{\textbf{\footnotesize Training}\\\textbf{\footnotesize steps}} &
    \shortstack{\textbf{Frame}\\\textbf{\footnotesize alignment}} &
    \shortstack{\textbf{Local}\\\textbf{\footnotesize distillation}} &
    \shortstack{\textbf{Block self-}\\\textbf{\footnotesize distillation}} &
    \textbf{\footnotesize Seed} & \textbf{\footnotesize Libri-S} & \textbf{\footnotesize Libri-L} & \textbf{\footnotesize Gutenberg} & \werhead & \nisqahead\\
    \midrule
    2,400 & \textendash & \textendash & \textendash & 70.85 & 84.72 & 80.07 & 81.43 & 79.27 & 3.488\\
    2,400 & $\checkmark$ & \textendash & \textendash & 1.77 & 2.67 & 2.31 & 2.37 & 2.28 & 4.253\\
    \addlinespace[2pt]
    450 & $\checkmark$ & \textendash & \textendash & 1.79 & 2.77 & 2.26 & 2.39 & 2.30 & 4.247\\
    450 & $\checkmark$ & $\checkmark$ & \textendash & 1.30 & 1.96 & 1.42 & 1.57 & \localDistillWER & \localDistillNISQA\\
    \addlinespace[2pt]
    450 + 150 & $\checkmark$ & \textendash & $\checkmark$ & 1.62 & 2.58 & 2.30 & 2.45 & 2.24 & 4.216\\
    450 + 150 & $\checkmark$ & $\checkmark$ & \textendash & 1.25 & 1.95 & 1.37 & 1.56 & 1.53 & 4.266\\
    \rowcolor[gray]{0.95}450 + 150 & $\checkmark$ & $\checkmark$ & $\checkmark$ & \textbf{1.16} & \textbf{1.93} & \textbf{1.32} & \textbf{1.45} & \textbf{1.47} & \textbf{4.280}\\
    \bottomrule
  \end{tabular}
\end{table*}

\begin{figure*}[!t]
\centering
\includegraphics[width=\textwidth]{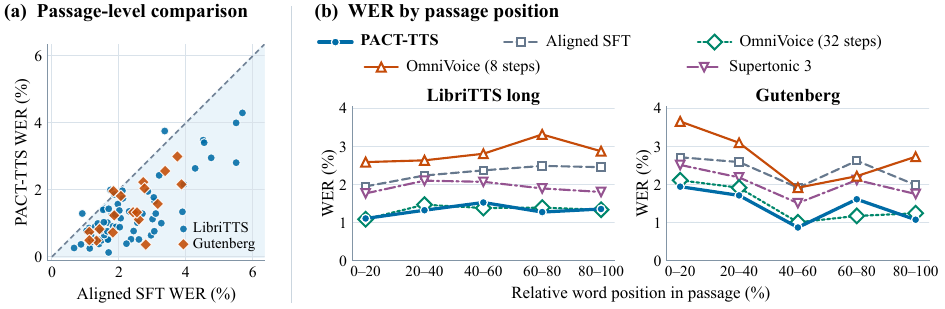}
\caption{\textbf{Long-form word errors by passage and position.} Each point in panel~a represents one passage. Points below the diagonal favor one-pass \mbox{PACT-TTS} over aligned SFT. For each of five configurations, panel~b pools errors and reference words across passages within each fifth of the text.}
\label{fig:passages}
\end{figure*}

All frames within a word share its embedding. Phoneme embeddings distinguish successive sounds within the word, which may explain why they yield lower WER than word embeddings alone, 2.84\% versus 4.29\%. Combining both cues further lowers WER to 2.28\%.

\paragraph{Training Objectives.}
Table~\ref{tab:pact-components} holds human codec targets fixed for the 2,400-step alignment ablation. Separately, aligned SFT outperforms direct $32{\to}1$ distillation from OmniVoice on the same texts, with 2.28\% versus 3.40\% WER.
Verified local distillation targets errors in the student's own speech. After 450 updates, it lowers WER on all four sets relative to GT alone. Mean WER falls from 2.30\% to \localDistillWER\% and NISQA-TTS rises from 4.247 to \localDistillNISQA.

With block self-distillation in the final 150 updates, omitting local distillation in the first 450 raises mean WER from 1.47\% to 2.24\%. To isolate self-distillation, we keep the first 450 updates of local distillation fixed. Adding block targets to GT supervision for the final 150 updates lowers WER on all four sets, from 1.53\% to 1.47\% on average. Local edits identify which replacements restore a word, while block targets teach the student to generate it together with its context.

\begin{table*}[!t]
  \centering\footnotesize
  \caption{\textbf{Local distillation before block self-distillation.} All variants share initialization, human codec targets, teacher proposals and training schedules. Bold marks the lowest WER and highest NISQA-TTS.}
  \label{tab:edit-verification}
  \setlength{\tabcolsep}{2pt}
  \renewcommand{\arraystretch}{1.00}
  \begin{tabular}{L{.224}L{.284}C{.068}C{.077}C{.077}C{.104}C{.075}C{.091}}
    \toprule
    & & \multicolumn{4}{c}{WER (\%)} & \multicolumn{2}{c}{Mean}\\
    \cmidrule(lr){3-6}\cmidrule(lr){7-8}
    \textbf{Local supervision} & \textbf{Selection rule} & \textbf{\footnotesize Seed} & \textbf{\footnotesize Libri-S} & \textbf{\footnotesize Libri-L} & \textbf{\footnotesize Gutenberg} & \werhead & \nisqahead\\
    \midrule
    GT only & Human codec targets only & 1.79 & 2.77 & 2.26 & 2.39 & 2.30 & 4.247\\
    \midrule
    Verified full edit & All proposed replacements & 1.46 & 1.99 & 1.48 & 1.62 & 1.64 & 4.272\\
    Random half & Either half at random & 1.46 & 2.11 & 1.49 & 1.69 & 1.69 & 4.265\\
    Verified half & One passing half & 1.49 & 2.02 & 1.48 & 1.66 & 1.67 & \textbf{4.283}\\
    All verified halves & Every passing half & 1.42 & 2.03 & 1.45 & 1.61 & 1.63 & 4.254\\
    \rowcolor[gray]{0.95}\textbf{Matched edits (ours)} & The sole passing half & \textbf{1.30} & \textbf{1.96} & \textbf{1.42} & \textbf{1.57} & \textbf{1.56} & 4.278\\
    \bottomrule
  \end{tabular}
\end{table*}

\paragraph{Local Verification Strategy.}
Table~\ref{tab:edit-verification} compares target selection rules on the same target words and teacher proposals before block self-distillation. Distilling all replacements from a verified proposal lowers mean WER from 2.30\% to 1.64\%, whereas taking a random half degrades WER to 1.69\% because some replacements work only in combination. Retaining one passing half yields 1.67\% WER and retaining every passing half reaches 1.63\%. By keeping a half only when its equal-sized complement fails, matched edits separate pronunciation-critical changes from incidental prosody, achieving the lowest WER on all four benchmarks at 1.56\% while using fewer supervised tokens than keeping all passing halves. Appendix~\ref{sec:edit-budget} ablates the edit budget per codebook.

\begin{figure*}[!t]
\centering
\includegraphics[width=\textwidth]{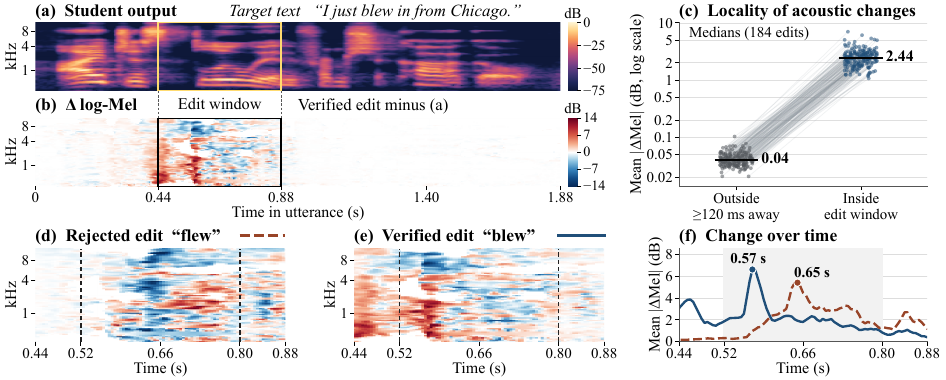}
\caption{\textbf{Local edits to \emph{blew}.} Panels a and b show the original output and log-Mel power changes. In c, lines pair regions within utterances and bars mark medians. In d and e, red and blue indicate increases and decreases. Dashed lines mark predicted word boundaries. Panel~f averages absolute changes over 80 Mel bands.}
\label{fig:case-study}
\end{figure*}

\subsection{Interaction Between Local Distillation and Self-Distillation}
\label{sec:refresh}

Figure~\ref{fig:pact-overview}b shows how verified local distillation supervises selected codec tokens near a misread word. In Figure~\ref{fig:pact-overview}c, a frozen copy of the student serves as the teacher for entire speech blocks. Local corrections may therefore improve both the student's pronunciation and the acoustic context its teacher uses during refinement.

Both students undergo verified local distillation before self-distillation. We vary only when we freeze the self-teacher that generates the 12-step block targets. Table~\ref{tab:refresh} shows that freezing it after local distillation yields lower WER and higher NISQA-TTS.

\begin{table}[!ht]
\centering\small
\caption{\textbf{Timing of self-teacher selection.} We freeze the teacher before or after local distillation. Lower WER and higher NISQA-TTS are better.}
\label{tab:refresh}
\setlength{\tabcolsep}{2pt}
\renewcommand{\arraystretch}{1.08}
\begin{tabular}{L{.56}C{.19}C{.25}}
\toprule
\textbf{When the teacher is frozen} & \textbf{\footnotesize WER (\%)} & \nisqahead\\
\midrule
Before local distillation & 1.99 & 4.249\\
\rowcolor[gray]{0.95}After local distillation & \textbf{1.47} & \textbf{4.280}\\
\bottomrule
\end{tabular}
\end{table}

Figure~\ref{fig:pact-edit} illustrates how a few token replacements change the recognized word from \emph{flew} to \emph{blew}. During iterative refinement, the teacher retains high-confidence tokens as context for subsequent predictions. A confident but incorrect token can therefore influence how the teacher fills neighboring positions. Correcting such errors early may limit their propagation. Distilling the refined block then teaches the student to predict the word and its surrounding speech jointly in one pass.

\subsection{Error Recovery and Acoustic Analysis}
\label{sec:errors}

\begin{table}[t]
\centering\small
\caption{\textbf{Word recovery and regression (\%).} WERR$\uparrow$ is relative WER reduction from aligned SFT. The last row uses mean WER and averages recovery$\uparrow$ and regression$\downarrow$ rates.}
\label{tab:recovery}
\setlength{\tabcolsep}{1.5pt}
\renewcommand{\arraystretch}{0.96}
\begin{tabular}{L{.30}C{.16}C{.15}C{.15}C{.24}}
\toprule
& & \multicolumn{2}{c}{Recovery} & \\
\cmidrule(lr){3-4}
\textbf{Test set} & \textbf{WERR} & \textbf{Sub.} & \textbf{Del.} & \textbf{Regression}\\
\midrule
Seed English & 34.12 & 47.02 & 45.00 & 0.25\\
LibriTTS short & 27.63 & 46.59 & 43.37 & 0.41\\
LibriTTS long & 42.59 & 52.83 & 59.01 & 0.31\\
Gutenberg & 38.92 & 46.04 & 53.26 & 0.23\\
\midrule
\textbf{Mean} & \textbf{35.62} & \textbf{48.12} & \textbf{50.16} & \textbf{0.30}\\
\bottomrule
\end{tabular}
\end{table}

\paragraph{Word Recovery.}
Table~\ref{tab:recovery} tracks reference words across ASR transcripts. \mbox{PACT-TTS} recovers 48.12\% of substitutions and 50.16\% of deletions in aligned SFT. Only 0.30\% of previously correct words become errors. Only WER counts insertions. On LibriTTS, recovery rates are higher on long passages than on short utterances by 15.6 percentage points for deletions and 6.2 for substitutions. Both models use the same alignment mechanism. The larger gap for omissions suggests that post-training helps the student use the frames already assigned to a word.

\paragraph{Long-Form Robustness.}
Figure~\ref{fig:passages}a shows that the full model improves on aligned SFT in 79 of 84 passages, with a median WER reduction of 0.89 percentage points. In Figure~\ref{fig:passages}b, \mbox{PACT-TTS} achieves lower WER than eight-step OmniVoice and Supertonic~3 in all five position bins on each long-form benchmark. By assigning each frame to a word before synthesis, \mbox{PACT-TTS} decouples progress through the text from acoustic prediction. Parallel prediction may thus limit error propagation, as later frames do not depend on earlier token choices.

\paragraph{Acoustic Evidence for Local Verification.}
\label{sec:word-case}
Across 184 verified edits, the median absolute log-Mel change after gain correction is 2.44\,dB inside the window and 0.04\,dB at least 120\,ms away.

Both edits in Figure~\ref{fig:case-study} replace one token per codebook. The edit that restores \emph{blew} yields a smaller mean change within the word than the edit that leaves \emph{flew} in the transcript, 2.29 versus 2.37\,dB. The verified edit peaks earlier, 50 versus 130\,ms after onset, closer to the distinguishing consonant. Selecting the larger change would favor the failed edit. We therefore verify word recovery in context before using an edit for supervision.

\section{Conclusion}
\mbox{PACT-TTS} uses word alignment to coordinate parallel predictions and trace errors back to acoustic frames. Matched edits identify groups of tokens that restore a word. Block self-distillation teaches the student to predict the word and its context together. Across four English benchmarks, one-pass \mbox{PACT-TTS} achieves 1.47\% WER and a NISQA-TTS score of 4.28. On both long-form sets, it achieves lower WER than 32-step OmniVoice with a speedup of approximately $28\times$. A second pass with the same weights lowers mean WER to 1.24\%.

\clearpage
\section*{Limitations}
Although \mbox{PACT-TTS} maintains consistent intelligibility on long passages, its one-pass predictions still trail the strongest autoregressive and multi-step baselines on short utterances. Table~\ref{tab:omnivoice-steps} shows that adding a second refinement pass lowers WER on both short-form benchmarks, indicating that acoustic context from initial predictions still helps pronunciation. Capturing this context within a single forward pass remains an open challenge.

This work primarily explores the feasibility of enabling a pretrained speech language model to synthesize audio through one-pass parallel decision-making. In the current training stage, we did not separately incorporate voice cloning, explicit style and prosody control, or multilingual and dialect alignment. In future work, we plan to scale up training with larger multi-speaker, multilingual and expressive speech corpora to extend this one-pass parallel framework to zero-shot voice cloning, controllable synthesis and broader linguistic coverage.

\bibliography{custom}
\appendix
\section{Experimental details}
\label{sec:protocol}

\paragraph{Baseline configurations.}
All systems synthesize the same input texts without voice cloning, using their respective preset voices and native sampling rates. We use the configurations in Table~\ref{tab:unified-quality} for Piper \citep{ohf2026piper}, Supertonic \citep{supertone2026supertonic2,supertone2026supertonic3}, MaskGCT \citep{wang2025maskgct}, SpeechT5 \citep{ao2022speecht5}, MagpieTTS v2607 \citep{nvidia2026magpie}, MOSS-TTS-Nano \citep{openmoss2026nano} and IndexTTS \citep{zhou2025indextts2,indexteam2026indextts25}. CosyVoice~3 RL completed 4,836 of the 4,837 LibriTTS short requests. We report WER and latency for the successful requests. We use ESPnet's Conformer variant of FastSpeech 2 with HiFi-GAN \citep{ren2021fastspeech2,kong2020hifigan} and three-step Matcha-TTS with Vocos \citep{mehta2024matcha,siuzdak2024vocos}. We use 32 refinement steps for OmniVoice \citep{zhu2026omnivoice} and ten diffusion steps per acoustic prediction for VoxCPM2 \citep{openbmb2026voxcpm2}. We evaluate CosyVoice~2 and the 2512 and 2512RL releases of CosyVoice~3 \citep{du2024cosyvoice2,du2025cosyvoice3}.

\paragraph{Long-form and chunked inference protocol.}
All 19 systems are evaluated at batch size 1 under their official or recommended inference pipelines. For baselines whose official interfaces support full passages or built-in sentence segmentation, we pass the complete text directly; for baselines subject to input-length limits, we follow their recommended segmentation sequentially without adding non-official cross-chunk batching wrappers, reflecting out-of-the-box latency and default prosodic continuity. For \mbox{PACT-TTS}, input text is partitioned by punctuation under a 64-phoneme block budget. Because non-autoregressive word-aligned blocks carry no sequential dependency across chunks, all blocks of a request are packed into a single parallel Qwen3 forward pass; the predicted codec sequences are concatenated and decoded into the complete 24\,kHz waveform in one Higgs Audio V2 pass.

\paragraph{Alignment, conditioning, and offline targets.}
Training word boundaries are extracted automatically using character-level CTC posteriors from \texttt{facebook/wav2vec2-base-960h} with \texttt{torchaudio} forced alignment, merging characters into words, placing boundaries at midpoints between adjacent words with leading and trailing pauses, and mapping intervals to 25\,Hz codec frame centers. Within each word, phoneme spans are subdivided proportionally using lexicon pronunciations and fixed average English phoneme duration priors; inference applies the same within-word subdivision to the predicted word spans. We follow OmniVoice's native text-only input pathway without adding auxiliary speaker IDs or a reference-audio encoder, synthesizing directly in the default preset voice without reference prompts. Each masked frame query adds a 16-dimensional Gaussian noise projection, sampled deterministically with a fixed seed at inference to distinguish frame queries within identical phoneme spans. All local verification edits and 12-step block distillation targets are constructed offline once prior to training on localized misread words, introducing zero overhead at inference.

\paragraph{Training and evaluation.}
We use rank-16 LoRA adapters for the query, value and output projections in attention and the down-projection in each feed-forward layer, and a rank-64 adapter for the codec prediction head. We train with AdamW using a peak learning rate of $1.8\times10^{-5}$, 35 warmup updates, weight decay of 0.005 and gradient clipping at norm 1. Each update includes 12 human recordings. Both auxiliary losses have weight 0.12. For evaluation, we transcribe complete waveforms with Whisper-large-v3 using greedy decoding and native timestamps for long passages. We apply the same English normalization to references and transcripts and compute corpus WER.

\section{Additional experimental results}
\label{sec:additional}
\subsection{Latency by benchmark and input length}
\begin{table*}[!t]
  \caption{\textbf{Median synthesis latency by benchmark.} Lower latency is better. We measure each request on one NVIDIA A100. Speedup measures how much faster \mbox{PACT-TTS} is than each baseline, using the geometric mean of the four baseline-to-\mbox{PACT-TTS} latency ratios.}
  \label{tab:speed-full}
  \centering
  \small
  \renewcommand{\arraystretch}{1.12}
  \setlength{\tabcolsep}{2.5pt}
  \setlength{\aboverulesep}{1.6pt}
  \setlength{\belowrulesep}{1.6pt}
  \begin{tabular}{w{l}{\dimexpr 124pt-2\tabcolsep\relax}*{5}{w{c}{\dimexpr(\linewidth-124pt)/5-2\tabcolsep\relax}}}
    \toprule
    & \multicolumn{2}{c}{Short utterances (ms)} & \multicolumn{2}{c}{Long passages (s)} & \multicolumn{1}{c}{Overall} \\
    \cmidrule(lr){2-3}\cmidrule(lr){4-5}\cmidrule(lr){6-6}
    \textbf{Model} & \textbf{Seed English} & \textbf{LibriTTS} & \textbf{LibriTTS} & \textbf{Gutenberg} & \speedhead \\
    \midrule
    \generationgroup{6}{Direct parallel}
    FastSpeech 2 Conformer & \underline{77.9} & \underline{80.6} & \underline{0.827} & \underline{0.829} & 1.50$\times$ \\
    Piper & 184.0 & 187.0 & 6.279 & 7.419 & 6.60$\times$ \\
    \addlinespace[1.5pt]
    \generationgroup{6}{Iterative parallel}
    Matcha-TTS & 165.6 & 168.3 & 1.158 & 1.148 & 2.57$\times$ \\
    Supertonic 2 & 244.0 & 247.7 & 5.437 & 5.170 & 6.69$\times$ \\
    Supertonic 3 & 239.6 & 246.1 & 5.616 & 5.347 & 6.76$\times$ \\
    MaskGCT & 2,571.6 & 2,591.4 & 84.982 & 88.254 & 87.66$\times$ \\
    OmniVoice (32 steps) & 1,042.7 & 1,050.0 & 18.087 & 17.610 & 25.34$\times$ \\
    \addlinespace[1.5pt]
    \generationgroup{6}{Autoregressive}
    SpeechT5 & 701.6 & 885.2 & 48.335 & 45.168 & 35.58$\times$ \\
    MagpieTTS & 134.6 & 171.6 & 9.105 & 8.815 & 6.84$\times$ \\
    MOSS-TTS-Nano & 1,988.5 & 2,530.2 & 106.054 & 103.294 & 89.83$\times$ \\
    IndexTTS 2.5 & 2,136.5 & 2,576.3 & 105.045 & 99.667 & 90.84$\times$ \\
    VoxCPM2 & 3,533.5 & 4,520.8 & 240.405 & 229.468 & 179.64$\times$ \\
    CosyVoice 2 & 3,355.7 & 4,082.5 & 170.817 & 172.024 & 147.68$\times$ \\
    CosyVoice 3 & 3,179.5 & 3,990.2 & 183.760 & 183.602 & 149.97$\times$ \\
    CosyVoice 3 RL & 3,095.4 & 3,824.2 & 181.133 & 178.137 & 145.76$\times$ \\
    Qwen3-TTS 0.6B Base & 6,468.8 & 8,228.0 & 388.095 & 353.956 & 304.88$\times$ \\
    Qwen3-TTS 1.7B Base & 7,023.8 & 8,924.2 & 412.572 & 395.547 & 331.58$\times$ \\
    Qwen3-TTS 1.7B CV & 7,441.9 & 10,063.3 & 552.502 & 587.665 & 411.71$\times$ \\
    \midrule
    \rowcolor[gray]{0.95}\textbf{PACT-TTS (ours)} & \textbf{44.9} & \textbf{47.5} & \textbf{0.647} & \textbf{0.613} & \textbf{\boldmath 1.00$\times$} \\
    \bottomrule
  \end{tabular}
\end{table*}

\begin{table*}[!t]
\centering\footnotesize
\caption{\textbf{Tail latency and input length scaling.} We report P95 latency across benchmarks and median latency by word count on LibriTTS test-clean. Lower latency is better.}
\label{tab:latency-details}
\setlength{\tabcolsep}{1.5pt}\renewcommand{\arraystretch}{1.03}
\begin{tabular}{L{.214}*{9}{C{.087}}}
\toprule
&\multicolumn{2}{c}{\textbf{Short P95 (ms)}}&\multicolumn{2}{c}{\textbf{Long P95 (s)}}&\multicolumn{5}{c}{\textbf{LibriTTS short by word count, P50 (ms)}}\\
\cmidrule(lr){2-3}\cmidrule(lr){4-5}\cmidrule(l){6-10}
\textbf{Model} & Seed & Libri & Libri & Guten. & 1--5 & 6--10 & 11--20 & 21--30 & 31--71\\
\midrule
\generationgroup{10}{Direct parallel}
    FastSpeech 2 Conformer & 88.5 & 162.0 & 0.934 & 0.965 & 75.9 & 79.0 & 80.1 & 82.7 & 130.2 \\
Piper & 200.1 & 358.6 & 12.437 & 10.913 & 180.3 & 183.2 & 185.6 & 190.4 & 198.2 \\
\addlinespace[1.5pt]
\generationgroup{10}{Iterative parallel}
    Matcha-TTS & 174.3 & 335.5 & 1.332 & 1.349 & 167.0 & 167.1 & 167.2 & 167.3 & 326.6 \\
Supertonic 2 & 256.4 & 299.8 & 6.199 & 5.670 & 232.8 & 237.9 & 247.1 & 260.4 & 286.0 \\
Supertonic 3 & 254.2 & 309.8 & 6.384 & 5.702 & 228.0 & 233.1 & 245.5 & 262.9 & 294.8 \\
MaskGCT & 2613.6 & 5369.3 & 91.927 & 94.522 & 2578.3 & 2578.9 & 2571.8 & 2603.9 & 5261.8 \\
OmniVoice (32 steps) & 1070.3 & 1093.9 & 22.335 & 21.485 & 1044.6 & 1043.7 & 1045.7 & 1054.4 & 1070.1 \\
\addlinespace[1.5pt]
\generationgroup{10}{Autoregressive}
    SpeechT5 & 1062.6 & 3221.9 & 56.608 & 53.169 & 243.1 & 461.2 & 887.0 & 1469.8 & 2632.5 \\
MagpieTTS & 197.9 & 566.6 & 11.934 & 10.271 & 52.3 & 94.4 & 171.8 & 275.0 & 476.3 \\
MOSS-TTS-Nano & 3291.1 & 8115.9 & 121.897 & 114.960 & 1408.3 & 1747.8 & 2339.0 & 3386.8 & 5346.6 \\
IndexTTS 2.5 & 2783.5 & 6863.2 & 116.754 & 116.920 & 1356.7 & 1775.3 & 2582.2 & 3770.3 & 5877.2 \\
VoxCPM2 & 5174.9 & 14268.0 & 269.846 & 261.085 & 1547.2 & 2544.8 & 4540.9 & 7401.2 & 12071.6 \\
CosyVoice 2 & 4744.2 & 11159.7 & 190.438 & 185.085 & 1785.3 & 2543.7 & 4048.5 & 6139.9 & 9512.2 \\
CosyVoice 3 & 4386.9 & 11824.3 & 206.179 & 195.181 & 1604.5 & 2410.1 & 3967.0 & 6186.7 & 9908.3 \\
CosyVoice 3 RL & 4334.1 & 11281.6 & 202.913 & 190.431 & 1493.5 & 2284.4 & 3813.3 & 5890.0 & 9589.6 \\
Qwen3-TTS 0.6B Base & 9407.9 & 26329.9 & 428.397 & 404.229 & 2465.1 & 4505.7 & 8266.1 & 13431.5 & 22080.9 \\
Qwen3-TTS 1.7B Base & 10471.5 & 28406.6 & 465.156 & 567.396 & 2538.3 & 4717.4 & 8957.1 & 14648.4 & 24132.5 \\
Qwen3-TTS 1.7B CV & 12143.8 & 32774.4 & 735.536 & 704.024 & 2806.5 & 5408.7 & 9849.9 & 16302.3 & 27290.7 \\
\midrule
\rowcolor[gray]{0.95}\textbf{PACT-TTS (ours)} & \textbf{47.5} & \textbf{79.2} & \textbf{0.715} & \textbf{0.731} & \textbf{44.6} & \textbf{44.4} & \textbf{46.2} & \textbf{55.2} & \textbf{67.3} \\
\bottomrule
\end{tabular}
\end{table*}

\paragraph{Short-utterance speedup and length scaling.}
The speed advantage of \mbox{PACT-TTS} does not rely on long-form chunking. On short utterances where no passage-level chunking occurs (Table~\ref{tab:speed-full}), median latency is 44.9\,ms on Seed English and 47.5\,ms on LibriTTS test-clean, ranking fastest among all 19 systems. Relative to direct and iterative parallel baselines, one-pass \mbox{PACT-TTS} runs $1.70\times$ to $1.73\times$ faster than FastSpeech 2 Conformer, $3.54\times$ to $3.69\times$ faster than three-step Matcha-TTS, and $22.11\times$ to $23.22\times$ faster than 32-step OmniVoice; against autoregressive systems, short-form speedups reach $70.81\times$ to $84.00\times$ over CosyVoice~3 and $156.43\times$ to $211.86\times$ over Qwen3-TTS 1.7B Base and CustomVoice.

Table~\ref{tab:latency-details} further isolates length scaling within LibriTTS test-clean. Even on the shortest single-block utterances of 1 to 5 words, \mbox{PACT-TTS} takes 44.6\,ms, already ahead of every baseline, including FastSpeech 2 Conformer at 75.9\,ms, MagpieTTS at 52.3\,ms, 32-step OmniVoice at 1,044.6\,ms ($23.4\times$), CosyVoice~3 at 1,604.5\,ms ($36.0\times$), and Qwen3-TTS 1.7B CustomVoice at 2,806.5\,ms ($62.9\times$). Across 1 to 20 words, median latency remains nearly flat between 44.4\,ms and 46.2\,ms, rising to 67.3\,ms in the 31 to 71 word bin, a $1.51\times$ increase. In contrast, autoregressive latency grows nearly linearly over the same span, increasing $9.11\times$ for MagpieTTS, $6.18\times$ for CosyVoice~3, and $9.51\times$ to $9.72\times$ for Qwen3-TTS 1.7B, where \mbox{PACT-TTS} reaches a $405.5\times$ single-utterance speedup over Qwen3-TTS 1.7B CustomVoice. Tail latency exhibits the same stability: 95th-percentile latency is 47.5\,ms on Seed English (only 2.6\,ms above the median), 79.2\,ms on LibriTTS test-clean ($2.05\times$ faster than FastSpeech 2 Conformer and $413.8\times$ faster than Qwen3-TTS 1.7B CustomVoice), and below 0.740\,s on both long-form corpora.

\subsection{Iterative refinement after one-pass training}
\label{sec:depth}
\begin{table*}[!t]
  \caption{\textbf{Effect of inference steps on OmniVoice and PACT-TTS.} We average WER (\%) and NISQA-TTS equally across the four sets. Short- and long-form latencies are geometric means of the corresponding corpus medians measured on one NVIDIA A100. Bold marks the lowest WER and latency and the highest NISQA-TTS in each column.}
  \label{tab:omnivoice-steps}
  \centering\small
  \setlength{\tabcolsep}{1.8pt}
  \renewcommand{\arraystretch}{1.00}
  \begin{tabular}{C{.063}*{5}{C{.078}C{.071}}C{.102}C{.09}}
    \toprule
    & \multicolumn{2}{c}{\textbf{Seed English}} & \multicolumn{2}{c}{\textbf{LibriTTS short}} & \multicolumn{2}{c}{\textbf{LibriTTS long}} & \multicolumn{2}{c}{\textbf{Gutenberg}} & \multicolumn{2}{c}{\textbf{Mean}} & \multicolumn{2}{c}{\textbf{Latency}} \\
    \cmidrule(lr){2-3}\cmidrule(lr){4-5}\cmidrule(lr){6-7}\cmidrule(lr){8-9}\cmidrule(lr){10-11}\cmidrule(lr){12-13}
    \textbf{Steps} & WER & NISQA & WER & NISQA & WER & NISQA & WER & NISQA & WER & NISQA & Short (ms) & Long (s) \\
    \midrule
    \generationgroup{13}{OmniVoice}
    1 & 131.31 & 3.255 & 117.58 & 3.183 & 96.26 & 3.116 & 96.00 & 3.109 & 110.29 & 3.166 & 53.2 & 1.311 \\
    2 & 69.81 & 3.657 & 89.23 & 3.518 & 89.17 & 3.116 & 89.53 & 2.967 & 84.44 & 3.314 & 85.9 & 1.842 \\
    4 & 8.67 & 3.988 & 12.57 & 3.998 & 13.28 & 4.076 & 11.34 & 4.149 & 11.46 & 4.053 & 150.5 & 2.976 \\
    8 & 2.50 & 4.156 & 3.14 & 4.092 & 2.85 & 4.263 & 2.73 & \textbf{4.344} & 2.80 & 4.214 & 277.4 & 5.115 \\
    16 & 1.53 & 4.130 & 1.78 & 4.140 & 1.53 & \textbf{4.270} & 1.57 & 4.265 & 1.60 & 4.201 & 538.2 & 9.328 \\
    32 & 1.23 & 4.056 & \textbf{1.55} & 4.238 & 1.34 & 4.238 & 1.50 & 4.296 & 1.41 & 4.207 & 1,046.3 & 17.847 \\
    \addlinespace[1.5pt]
    \generationgroup{13}{PACT-TTS (ours)}
    1 & 1.16 & 4.311 & 1.93 & 4.296 & 1.32 & 4.240 & 1.45 & 4.272 & 1.47 & 4.280 & \textbf{46.2} & \textbf{0.630} \\
    2 & \textbf{0.98} & 4.424 & 1.67 & 4.324 & 1.13 & 4.235 & \textbf{1.19} & 4.248 & 1.24 & 4.308 & 106.1 & 0.806 \\
    4 & \textbf{0.98} & \textbf{4.459} & 1.65 & \textbf{4.382} & \textbf{1.07} & 4.238 & 1.21 & 4.273 & \textbf{1.23} & \textbf{4.338} & 199.1 & 1.131 \\
    \bottomrule
  \end{tabular}
\end{table*}

\mbox{PACT-TTS} retains OmniVoice's capacity for iterative refinement after one-pass training. With weights and word boundaries fixed, we mask low-confidence codec tokens and predict them again using the retained tokens as context. Table~\ref{tab:omnivoice-steps} shows that two-pass \mbox{PACT-TTS} reaches 1.24\% WER and 4.308 NISQA-TTS, improving on 32-step OmniVoice on both measures. Its long-form latency is 0.806\,s, compared with 17.847\,s for 32-step OmniVoice.

Computed from unrounded means, the first refinement accounts for 93.8\% of the WER reduction from one to four passes, suggesting that the initial prediction supplies much of the acoustic context needed for correction. Two further passes lower WER from 1.24\% to 1.23\% and raise NISQA-TTS by 0.030, with long-form latency reaching 1.131\,s.

\subsection{Edit budget for local distillation}
\label{sec:edit-budget}
Table~\ref{tab:edit-budget} compares edit budgets per codebook before block self-distillation, complementing the target selection ablation in Table~\ref{tab:edit-verification}.

\begin{table}[!ht]
  \centering\small
  \caption{\textbf{Edit budget.} We vary positions per codebook (Pos.) and report replacements per half (Edits). Bold marks the lowest mean WER (\%) and highest mean NISQA-TTS after local distillation on budget-specific words or 68 shared words. The first budget-specific pair matches the 450-step local model in Table~\ref{tab:pact-components}.}
  \label{tab:edit-budget}
  \setlength{\tabcolsep}{1.7pt}
  \renewcommand{\arraystretch}{1.08}
  \begin{tabular}{C{.114}C{.134}C{.164}C{.212}C{.164}C{.212}}
    \toprule
    & & \multicolumn{2}{c}{Budget-specific} & \multicolumn{2}{c}{Shared (68)}\\
    \cmidrule(lr){3-4}\cmidrule(lr){5-6}
    \textbf{Pos.} & \textbf{Edits} & \werhead & \nisqahead & \werhead & \nisqahead\\
    \midrule
    2 & 8 & \textbf{\localDistillWER} & \textbf{\localDistillNISQA} & \textbf{1.60} & 4.240\\
    4 & 16 & 1.61 & 4.226 & 1.81 & 4.233\\
    6 & 24 & 1.71 & 4.257 & 1.85 & \textbf{4.269}\\
    8 & 32 & 1.67 & 4.229 & 1.68 & 4.222\\
    \bottomrule
  \end{tabular}
\end{table}

\paragraph{Choosing the edit budget.}
A larger edit budget changes both the number of supervised tokens and the set of words that pass verification. Table~\ref{tab:edit-budget} separates these effects by repeating the comparison on 68 words shared across budgets. Two proposed positions per codebook yield the lowest WER under both selection schemes. On the shared words, WER is 1.60\% at two positions per codebook and ranges from 1.68\% to 1.85\% at larger budgets.

On the same 68 words, NISQA-TTS peaks at six positions per codebook, where WER is also highest. The two metrics thus favor different budgets. We use two positions per codebook for intelligibility. This is the smallest budget that lets both halves cover all eight codebooks.

\end{document}